\documentclass[conference,letterpaper,10pt]{IEEEtran}

\usepackage{cite}
\usepackage{amsmath,amssymb,amsfonts}
\usepackage{algorithmic}
\usepackage{graphicx}
\usepackage{textcomp}
\usepackage{xcolor}
\usepackage{algorithm}
\usepackage{booktabs}
\usepackage{url}
\usepackage{tikz}
\usepackage{pgfplots}
\pgfplotsset{compat=1.16}
\usetikzlibrary{arrows.meta,positioning,calc,fit,backgrounds,shapes.geometric}
\def\BibTeX{{\rm B\kern-.05em{\sc i\kern-.025em b}\kern-.08em
    T\kern-.1667em\lower.7ex\hbox{E}\kern-.125emX}}

\tikzset{
  blk/.style={draw, rounded corners=2pt, align=center, font=\scriptsize,
              minimum height=6mm, inner sep=3pt, fill=blue!6},
  gie/.style={draw, rounded corners=2pt, align=center, font=\scriptsize,
              minimum height=6mm, inner sep=3pt, fill=green!10},
  capb/.style={draw, rounded corners=2pt, align=center, font=\scriptsize,
              minimum height=6mm, inner sep=3pt, fill=orange!12},
  gate/.style={draw, align=center, font=\scriptsize, fill=red!8,
               trapezium, trapezium left angle=70, trapezium right angle=110,
               trapezium stretches=true, minimum width=30mm, minimum height=6mm},
  fl/.style={-{Latex[length=2mm]}, thick}
}

\begin{document}

\title{Geometry-Gated Selective Curation at the Edge:\\ A Deployed Multi-Camera Pipeline for\\ Smart Road-Infrastructure Surveys}

\author{\IEEEauthorblockN{1\textsuperscript{st} Gautham Ramkumar}
\IEEEauthorblockA{\textit{Robotics and Automation} \\
\textit{Sri Ramakrishna Engineering College}\\
Coimbatore, India \\
gauthamramkumar.2110013@srec.ac.in}
\and
\IEEEauthorblockN{2\textsuperscript{nd} Manoj Manohar Karnekar}
\IEEEauthorblockA{\textit{Department of Physics} \\
\textit{Indian Institute of Technology Madras}\\
Chennai, India \\
ph20d029@smail.iitm.ac.in}
}

\maketitle

\begin{abstract}
Smart-city road-infrastructure monitoring depends on imagery gathered by survey
vehicles, yet a rig that records continuously yields terabytes per day of which
almost nothing is useful. A conventional NVIDIA DeepStream pipeline compounds
this: it batches every sensor through continuous inference, writes every
detection to disk, and reads frames only after the on-screen display has burned
bounding boxes into the buffer. We instead move selection into the acquisition
loop at the edge. A foveated cross-camera trigger uses a wide field-of-view
detector to fire a co-mounted narrow-view 4K camera only when a target is fully
framed and large enough, decoding it on 1.2 percent of frames rather than
saturating the GPU. A four-stage curation cascade stores 35.5 percent fewer
images than per-detection saving. A dual-branch graph tapped before the overlay
yields clean, geotagged pixels. Deployed on a Jetson AGX Orin, the system curated
2,714 anomaly records into 1,750 images at 43-58 W.
\end{abstract}


\section{Introduction}
No longer are models the constraint in deployment of edge perception systems,
it's data. A detector has to be trained (and regularly updated) on imagery that
is similar to the intended operating domain (a set of cameras, mounting geometry,
illumination and scene types to which the detector will be deployed). The typical
method for collecting imagery for a system that observes the world as it moves is
a mobile survey, in which imagery is recorded continuously as a vehicle traverses
a route. We show and apply our system in one challenging instance of this
problem, that is, monitoring for road infrastructure where the targets are
cracks, potholes, faded lane markings and road-side assets. However the
collection mechanisms it introduces are agnostic to the domain, by construction;
they are based on the confidence of the detector, and the geometry of the
field-of-view, and not on any road-specific cue.

Imagine one of these that has multiple cameras mounted on its roof that are
running at 30 frames per second. In a day it produces terabytes of video, but a
vehicle in traffic spends almost all of its time looking at nominal road surface.
The vast majority of frames are either empty (defect-free asphalt) or duplicated (the same pothole in 30 successive frames). That redundancy is costly
three ways: storage on the vehicle, bandwidth to transport it to the cloud and by
far the most expensive: the human time required to locate and label the few
frames that have value.

The typical pipeline approach (record all data, infer and filter later, away from
the sensor) takes each of these decisions into a post-processing operation, well
removed from the sensor. We take the opposite view: the selection should be
performed inside the acquisition loop, at the edge device, where and when
redundant and irrelevant frames are discarded before being written to disk. This turns a data-engineering chore into a perception-systems problem with a clear goal: keeping the best frames per amount of storage, energy usage, and downstream labelling effort. This is the organizing idea of the
present paper.

We use NVIDIA DeepStream SDK~\cite{nvidia2024deepstream} and a YOLO
detector~\cite{jocher2023yolov8,ultralytics2024yolov11}. It is a robust framework
for live video analytics and display, and it's not a ``natural'' framework to be
used as a clean data collection tool because using it that way runs against its grain. The paper makes three contributions, which address three default failure
modes of DeepStream based collection:

\begin{itemize}
\item Compute: Do not include the high resolution camera in the inference batch.
The wide-angle camera is mounted on the vehicle and runs a detection algorithm, while it serves as a cue for a co-mounted narrow-FOV high-resolution camera whose view it already covers. It takes only FOV-ratio geometry, without an
extrinsic calibration, and casts the footprint of the high-res camera onto the
wide frame and only fires a capture if a target shows up within the frame and is
big enough (Section~\ref{sec:fov}). That camera is never used by
\texttt{nvstreammux}, so it is decoded only on the rare frames that fire; in a live run, that is 16 captures out of 1,374 pole-bearing frames ($\sim$1.2\%), avoiding the cost of a stream that alone saturates the GPU at $<$10 fps (Section~\ref{sec:eval}).

\item Storage: drop frames (out of domain and redundant) before writing to disk. A
four-stage on-device curation cascade (per-class confidence, geometric ROI/scale,
camera-class routing, and IoU temporal-redundancy suppression) is implemented to
block subvalue detections prior to host copy and disk write, with a simple yield model that relates each stage of the cascade to the write rate (Section~\ref{sec:cascade}). In deployment it stores 35.5\% fewer images than
a naive single image per detection policy (Section~\ref{sec:eval}).

\item Data quality: archive overlay-free pixels, still associated with their
metadata. By applying this approach, a decoupled dual-branch GStreamer graph
extracts each frame prior to drawing bounding boxes and the saved images contain
no rendered overlay, but are still associated with their detection metadata and
GPS fix (Sections~\ref{sec:clean-extract}--\ref{sec:clean}). This eliminates one
hidden fault condition in the stock tooling which reads pixels on the OSD pad
after boxes have been burned into the buffer.
\end{itemize}

We validate all three on a live road survey conducted on a Jetson AGX Orin,
reporting the yield of datasets, class distribution, throughput scaling and
steady power and thermal metrics (Section~\ref{sec:eval}), and publish a
generalized open-source implementation of the core of the pipeline, which
includes clean-capture, redundancy-suppression, and session-rotation.

In this paper, it is not the training problem but the collection problem that is
addressed. It closes three gaps that can be measured at collection time: (1) continuous inference cost from a high-resolution sensor, (2) storage redundancy from persistent detections, and (3) pixel corruption caused by the OSD render path; all three are independent of any downstream model. It is an interesting follow-on question whether a detector trained on the
curated corpus performs better than a detector trained on exhaustively recorded
data; the answer to this question will require holding the collection pipeline
constant and only changing the curation policy between matched training runs, an
ability the released artifact is designed to facilitate. The current study sets
up the infrastructure and its operating range.

\section{Related Work}\label{sec:related}
\textbf{Edge video analytics.} DeepStream~\cite{nvidia2024deepstream} is built on
GStreamer~\cite{gstreamer2024} to support batched multi-stream inference on
NVIDIA Jetson and discrete GPUs, and is supported by Python bindings for metadata
access~\cite{nvidia2024deepstreampython}. The sample applications in the bundle
focus on live analytics and display: detections are plotted on the frames to be
displayed. It's the other way around here, and the interesting logic is which
frames don't get saved: our use of the same substrate is inverted; frames are a
product to be archived, overlays are an artifact to be avoided.

\textbf{Active and selective data acquisition.} Active learning~\cite{settles2009active} selects which unlabelled samples to annotate, from core-set selection~\cite{sener2018coreset} to uncertainty-based strategies scaled to object detection for autonomous driving~\cite{haussmann2020scalable}; frame-selection and key-frame methods reduce video redundancy. These are
typically used offline on existing data, to optimise labelling budget after data
was acquired. Instead, we take selection to the edge in the acquisition loop
where constraints are real-time compute and energy, not a labelling budget, and
where a discarded frame is never stored.

\textbf{Foveated and multi-resolution sensing.} In biological and computational
vision, a broad low-resolution field is used to focus a narrow high-resolution
field known as a ``fovea''~\cite{itti2001saliency}. The configuration of multiple
cameras with different focal lengths is also frequently used in
autonomous-driving data sets~\cite{caesar2020nuscenes,geiger2012kitti}, but it is
common for all cameras to be used constantly and for the data to be merged at the
end of the recording. We use one camera's detections as a gate to determine
whether to capture at all or not for another camera, based purely on FOV geometry
-- which we are not aware of being used in collection pipelines using DeepStream.

\textbf{Road-anomaly datasets and detection.} Public road-damage
benchmarks~\cite{arya2022rdd2022} and urban-scene
datasets~\cite{cordts2016cityscapes} are recorded and curated offline. It is the
on-vehicle machinery that produces a curated, geotagged corpus in the first
place; our work is upstream of such datasets.

\section{System Overview}\label{sec:overview}
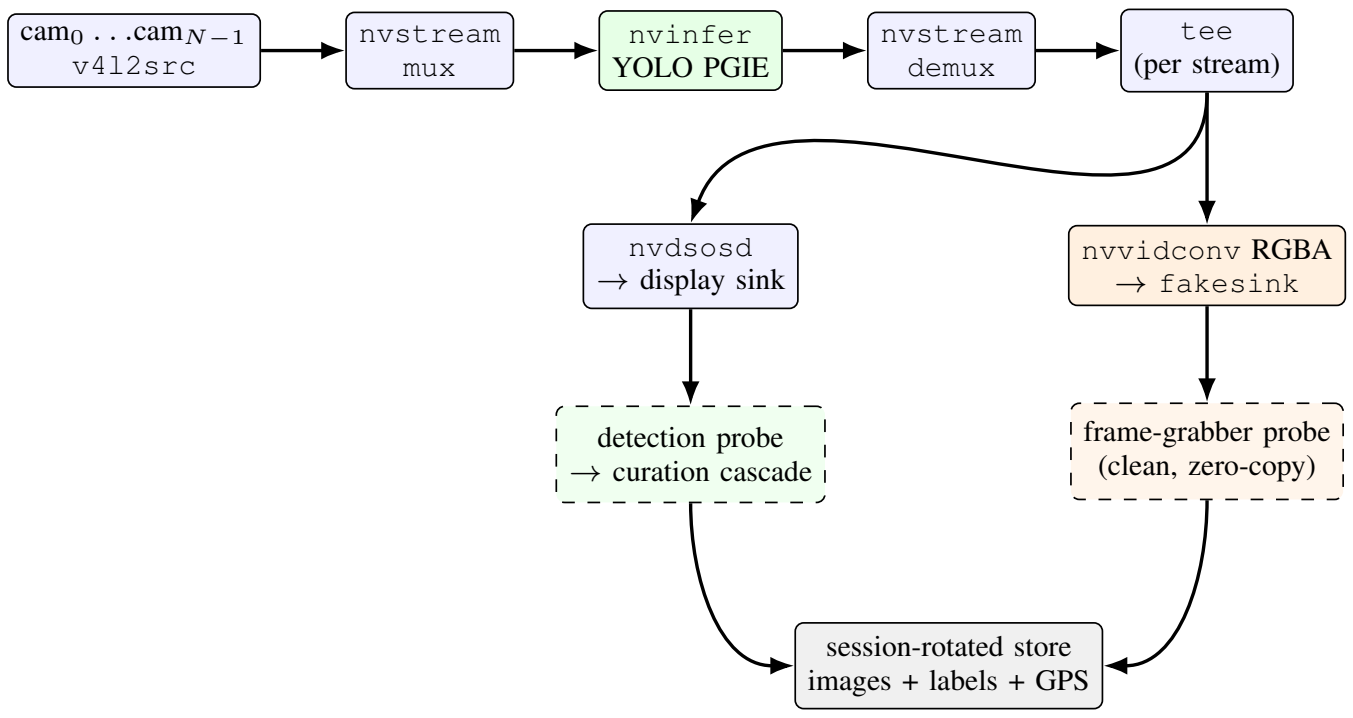
\begin{figure}[htbp]
\centering
\resizebox{\columnwidth}{!}{%
\begin{tikzpicture}[
    node distance=6mm and 7mm, font=\scriptsize,
    probe/.style={draw, dashed, rounded corners=2pt, align=center,
                  font=\scriptsize, inner sep=3pt, minimum height=8mm}]
  \node[blk] (cams) {cam$_0\ldots$cam$_{N-1}$\\\texttt{v4l2src}};
  \node[blk, right=of cams] (mux)  {\texttt{nvstream}\\\texttt{mux}};
  \node[gie, right=of mux]  (pgie) {\texttt{nvinfer}\\YOLO PGIE};
  \node[blk, right=of pgie] (demux){\texttt{nvstream}\\\texttt{demux}};
  \node[blk, right=of demux](tee)  {\texttt{tee}\\(per stream)};
  \draw[fl] (cams)--(mux); \draw[fl] (mux)--(pgie);
  \draw[fl] (pgie)--(demux); \draw[fl] (demux)--(tee);

  \node[blk,  below=11mm of pgie] (osd)
        {\texttt{nvdsosd}\\$\rightarrow$ display sink};
  \node[capb, below=11mm of tee]  (clean)
        {\texttt{nvvidconv} RGBA\\$\rightarrow$ \texttt{fakesink}};

  \node[probe, fill=green!6,  below=8mm of osd]   (probeA)
        {detection probe\\$\rightarrow$ curation cascade};
  \node[probe, fill=orange!8, below=8mm of clean] (probeB)
        {frame-grabber probe\\(clean, zero-copy)};

  \coordinate (pm) at ($(probeA.south)!0.5!(probeB.south)$);
  \node[blk, fill=gray!12, below=10mm of pm, anchor=north] (store)
        {session-rotated store\\images + labels + GPS};

  \draw[fl] (tee.south) to[out=-90,in=90] (clean.north);
  \draw[fl] (tee.south) to[out=-90,in=70] (osd.north);
  \draw[fl] (osd)--(probeA);
  \draw[fl] (clean)--(probeB);
  \draw[fl] (probeA.south) to[out=-90,in=180] (store.west);
  \draw[fl] (probeB.south) to[out=-90,in=0]   (store.east);
\end{tikzpicture}}
\caption{Dual-branch architecture. After the shared detector and \texttt{tee},
each per-stream path splits into a display branch (left, for live monitoring
only) and a clean branch (right, supplying overlay-free, zero-copy frames). The
detection probe runs the curation cascade and pairs metadata with the clean
frame and GPS fix before any write to disk.}
\label{fig:arch}
\end{figure}

\begin{figure}[htbp]
\centerline{\includegraphics[width=\columnwidth]{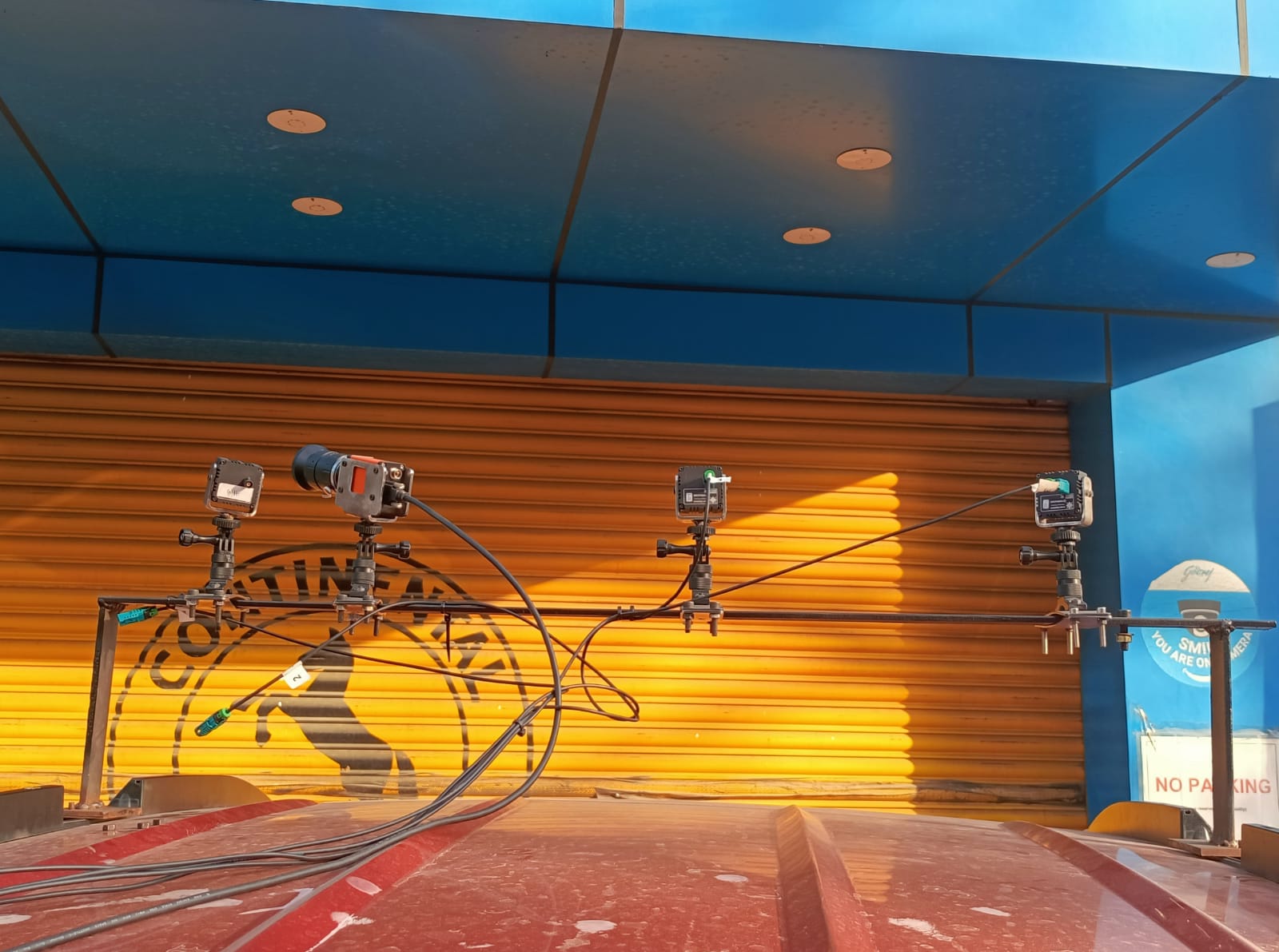}}
\caption{Deployed multi-camera rig on the survey vehicle roof: three
global-shutter monocular CSI cameras (wide FOV) and one narrow-FOV 4K camera
(the large lens, second from left) co-mounted on a single bar. The 4K sensor is
boresight-aligned with the adjacent wide camera, which lets a cheap wide-angle
detection gate a high-detail 4K capture by FOV geometry (Section~\ref{sec:fov}).}
\label{fig:rig}
\end{figure}

The pipeline ingests $N$ heterogeneous cameras (wide angle CSI, narrow FOV high resolution industrial, USB or stereo) into a single Jetson. On a roof bar
(Fig.~\ref{fig:rig}) are deployed three cameras with global-shutter (Argus,
$\sim$105\textdegree{} horizontal FOV) and one narrow-FOV 4K USB camera ($\sim$45\textdegree), and one
ZED stereo camera (two imagers) is running a parallel pipeline, the 4K camera can be used as the narrow FOV high-detailed sensor, and it is co-mounted and roughly boresight aligned with the adjacent wide camera. The wide angle streams are batched by
\texttt{nvstreammux} and run once through a primary YOLO detector
(\texttt{nvinfer}, PGIE) and then once again split up by \texttt{nvstreamdemux}
per stream. This narrow-FOV high-resolution camera is intentionally excluded from
this batched detector: it is not used for inference, and is only decoded upon
firing of the foveated trigger (Section~\ref{sec:fov}), as that's what keeps its
cost off the compute budget. For each per-stream path, it splits the path into
two separate paths (Fig.~\ref{fig:arch}): Display branch (\texttt{nvdsosd}
$\rightarrow$ sink): This is the path used to draw bounding boxes for live
monitoring and is never captured. Clean branch (\texttt{nvvideoconvert}
$\rightarrow$ RGBA caps $\rightarrow$ \texttt{fakesink}): This is the path used
to present overlay-free frames in zero-copy NVMM memory to a capture probe.

A detection probe on the OSD sink pad reads the YOLO metadata and triggers the
curation cascade, while a frame-grabber probe on the clean branch maintains the
matched overlay-free frame. The image is encoded and the detection metadata is
added to the archived image; this ensures the metadata is frame-synchronized with
the image, as the pre-OSD buffer is shared by both branches.

\section{Foveated Cross-Camera Triggering}\label{sec:fov}
$W$ and $H$ are a wide-angle camera and a narrow-FOV high-resolution camera,
respectively, both of which are rigidly mounted together and are approximately
boresight-aligned. $W$ runs continuous detection; $H$ produces high detail imagery but does not go through the detector. The challenge is to determine, given a
detection in $W$, whether $H$ is sufficiently targeting the same detection for an
effort to capture it to be worthwhile.

\subsection{ROI projection}
If we make the assumption that $H$ has a pinhole model with its optical axes
approximately parallel to $W$'s, then the angular footprint of $H$ is a sub
window of the image of $W$. This sub-window is nominally centred but in practice offset, because the two cameras are side by side rather than coaxially. The geometric equation~\eqref{eq:roisize} requires only the two FOV ratios, and is extrinsic-calibration free.
This is where its strength lies, as it is capable of coarse alignments which are
possible on a field vehicle. We deployed the wide camera with a width of
$\sim$105\textdegree{} horizontally, and the 4K camera was
$\sim$45\textdegree{} horizontally, which is $\sim$2.3$\times$ optical narrowing.
The offsets of the mounting $(\sigma_x, \sigma_y)$ are set to $(0, 0.1)$ to move
the ROI slightly off centre to align with the boresight of the roof-bar rig.

\begin{equation}
w_{\text{roi}} = \frac{\phi^H_x}{\phi^W_x}\,\mathit{Width}, \qquad
h_{\text{roi}} = \frac{\phi^H_y}{\phi^W_y}\,\mathit{Height},
\label{eq:roisize}
\end{equation}
\begin{align}
x_{\text{roi}} &= \tfrac{1}{2}(\mathit{Width}-w_{\text{roi}})\,(1+\sigma_x),\\
y_{\text{roi}} &= \tfrac{1}{2}(\mathit{Height}-h_{\text{roi}})\,(1+\sigma_y),
\end{align}

\subsection{Containment and scale gating}
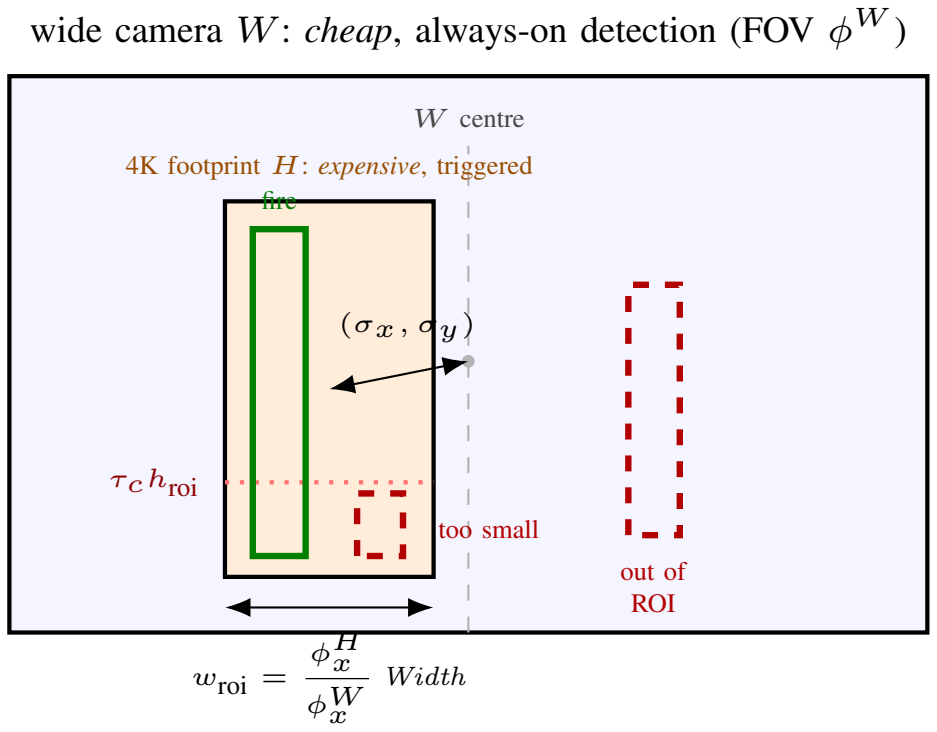
\begin{figure}[htbp]
\centering
\begin{tikzpicture}[scale=0.92, font=\scriptsize, lbl/.style={font=\tiny}]
  \draw[thick, fill=blue!4] (0,0) rectangle (6.6,4.0);
  \node[anchor=south, font=\scriptsize] at (3.3,4.05)
        {wide camera $W$: \emph{cheap}, always-on detection (FOV $\phi^W$)};
  \draw[gray!60, dashed] (3.3,0.0)--(3.3,3.5);
  \node[gray!55!black, lbl, anchor=south] at (3.3,3.5) {$W$ centre};
  \fill[gray!60] (3.3,1.95) circle (1.3pt);

  \draw[thick, fill=orange!15] (1.55,0.4) rectangle (3.05,3.1);
  \node[orange!60!black, lbl, anchor=south] at (2.30,3.12)
        {4K footprint $H$: \emph{expensive}, triggered};
  \draw[{Latex}-{Latex}, thin] (3.3,1.95)--(2.30,1.75);
  \node[lbl, anchor=south] at (2.86,1.95) {$(\sigma_x,\sigma_y)$};

  \draw[red!55, dotted, thick] (1.55,1.08)--(3.05,1.08);
  \node[red!55!black, lbl, anchor=east] at (1.51,1.08) {$\tau_c h_{\text{roi}}$};

  \draw[green!50!black, very thick] (1.75,0.55) rectangle (2.13,2.9);
  \node[green!50!black, lbl, anchor=south] at (1.94,2.91) {fire};

  \draw[red!70!black, very thick, dashed] (2.5,0.55) rectangle (2.83,1.0);
  \node[red!70!black, lbl, anchor=west] at (2.95,0.74) {too small};

  \draw[red!70!black, very thick, dashed] (4.45,0.7) rectangle (4.82,2.5);
  \node[red!70!black, lbl, anchor=north, align=center] at (4.63,0.64) {out of\\ROI};

  \draw[{Latex}-{Latex}, thin] (1.55,0.18)--(3.05,0.18);
  \node[anchor=north, lbl] at (2.30,0.14)
        {$w_{\text{roi}}=\dfrac{\phi^H_x}{\phi^W_x}\,\mathit{Width}$};
\end{tikzpicture}
\caption{Foveated trigger, grounded in the deployed rig. The wide camera $W$ runs
cheap detection on \emph{every} frame; the narrow-FOV 4K camera $H$ yields
expensive high-detail imagery and is never run through the detector. Using only
the FOV ratios~\eqref{eq:roisize}, $H$'s angular footprint is projected into $W$'s
frame as the region of interest (ROI, orange). Because the two cameras are
co-mounted \emph{side by side} rather than coaxially, this footprint is
\emph{offset} from $W$'s centre (dashed) by the per-rig mounting terms
$(\sigma_x,\sigma_y)$, drawn exaggerated here for clarity. A wide detection fires
a 4K capture only when it lies fully inside the ROI \emph{and} is taller than the
class scale threshold $\tau_c h_{\text{roi}}$~\eqref{eq:fire} (solid green,
``fire''); detections outside the ROI or below the threshold are skipped (dashed
red). Because $H$ is markedly narrower than $W$, the ROI is a tall
strip, matching the portrait 4K view used to capture roadside poles
(Fig.~\ref{fig:foveated-real}).}
\label{fig:fov}
\end{figure}

Assume that a $W$-detection of class $c$ has box
$b = (b_x, b_y, b_w, b_h)$. $H$ is only activated if $b$ is completely within the
projected ROI and the apparent height is larger than a class specific fraction
$\tau_c$ of the ROI's height (Fig.~\ref{fig:fov}). Containment ensures that the structure will not be
cut off in the high resolution setting; the scale term $\tau_c$ ensures that the
object is close enough to be of use (e.g. for tall road-side poles, use
$\tau = 1/4$, and for smaller ones, use $\tau = 1/8$). This
containment-and-scale test is at the second stage of the curation cascade
(Section~\ref{sec:cascade}), with the remaining stages covering confidence,
camera-class routing and temporal redundancy.

\begin{equation}
\text{fire}_H(b,c) =
\underbrace{[\,b\subseteq \mathcal{R}\,]}_{\text{fully framed}} \;\wedge\;
\underbrace{[\,b_h \ge \tau_c\,h_{\text{roi}}\,]}_{\text{large enough}},
\label{eq:fire}
\end{equation}

\section{On-Device Curation Cascade}\label{sec:cascade}
Each detection undergoes a series of gates in order and only a frame that
survives all gates will be written (Algorithm~\ref{alg:probe}). Order matters: cheap, high-rejection tests run first, so that expensive ones (image copy, disk I/O) execute rarely.

\paragraph{Stage 1 -- Per-class confidence gate.} There are thresholds
$\theta_c$ for each class $c$, and a detection is dropped if
$\text{conf} < \theta_c$. The detectability of the anomaly classes varies
greatly, and thresholds are needed per class, not just globally. We have various
types of uses for our deployment, such as $\theta = 0.25$ for potholes and $0.30$
for blurry markings (where the weak signal is acceptable, otherwise faint defects
would not be detected), while $0.60$ for cracks and $0.75$ for poles (where high
confidence is required to avoid false positives). The thresholds are not based on
the frequency of the classes in the corpus, but on how well a class is detected
and how often it will be confused with other classes, so a rare but valuable
class will not be preferentially dropped: even a faint and sparse defect will be accepted with low confidence, while easily confused classes are held strict. To completely remove a class from the class list, set
$\theta \rightarrow 1$.

\paragraph{Stage 2 -- Geometric ROI/scale gate.} The containment-and-scale test,
\eqref{eq:fire}, directly applies to the classes that drive a high-resolution
capture; for the wide camera it filters out detections which are too small or too peripheral to be useful.

\paragraph{Stage 3 -- Camera--class routing.} A routing table associates (class,
camera) into whether and where the capture is stored, such that a class is only
captured from the camera best suited for capturing that class (e.g., a tall
structure is captured from the high resolution camera, markings on a surface is
captured from the forward wide camera). This eliminates redundant pictures of one
object from multiple cameras.

\paragraph{Stage 4 -- IoU temporal-redundancy gate.} A short-horizon memory prevents re-captures of the same object within a short time. For stream $s$ and class $c$
it stores recent boxes with timestamps. Entries older than $\Delta$ are evicted.
In deployment we use $\rho = 0.95$ and a short $\Delta = 1$ s, and a box is suppressed only when it is very similar to a recent box; this is what reduces ``a pothole seen for a second'' to a single stored frame.

\begin{equation}
\exists\,(b',t')\in M_{s,c}:\; t-t' \le \Delta \;\wedge\;
\mathrm{IoU}(b,b') \ge \rho,
\label{eq:iou}
\end{equation}

\subsection{Yield model}
Assume that the detection rate per stream (detections/s) is $\lambda$. The closed
form representation of the temporal gate is useful: a single object persisting across a memory window of $\Delta$ seconds at detector rate $f$ yields only one stored frame, with local admission fraction $\eta_4 \approx 1/(f\Delta)$. The
number of events stored and the number of events uploaded scale with
$\lambda_{\text{write}}$; coverage (number of distinct objects and locations
captured) is preserved, provided that each gate discards redundant and out-of-domain inputs. Design is thus aimed at reducing the value of $\eta_k$ on
redundancy and irrelevance and maintaining it close to $1$ on novel in-domain
anomalies. The 35.5\% reduction in image counts needed to store the corpus is due
directly to the two stage fractions observed here: the geometric gate has
$\eta_2 \approx 0.012$, and the temporal gate has $\eta_4 \approx 1/(f\Delta)$ per
persistent object ($\approx$0.04 for a frame rate of $f = 25$ fps, a persistent
object of duration $\Delta = 1$ s).

\begin{equation}
\lambda_{\text{write}} = \lambda \prod_{k=1}^{4} \eta_k .
\label{eq:yield}
\end{equation}

\begin{algorithm}[htbp]
\caption{Per-frame curation (detection-probe callback)}
\label{alg:probe}
\begin{algorithmic}[1]
\REQUIRE batch meta $B$, clean-frame buffers $F$, GPS fix $g$
\FOR{each frame meta $m \in B$}
  \STATE $s \gets m.\text{pad\_index}$;\quad $I \gets F[s]$ \COMMENT{clean frame}
  \FOR{each object meta $o \in m$}
    \IF{$o.\text{conf} < \theta_{o.\text{class}}$}
      \STATE \textbf{continue} \COMMENT{S1}
    \ENDIF
    \IF{$o$ drives HR capture $\wedge\ \neg\,\text{fire}_H(o.\text{box},o.\text{class})$}
      \STATE \textbf{continue} \COMMENT{S2}
    \ENDIF
    \IF{$\neg\,\text{route}(o.\text{class},s)$}
      \STATE \textbf{continue} \COMMENT{S3}
    \ENDIF
    \IF{$\text{redundant}(s,o.\text{class},o.\text{box},t)$ by \eqref{eq:iou}}
      \STATE \textbf{continue} \COMMENT{S4}
    \ENDIF
    \STATE $\textsc{Persist}(I,o,g)$;\quad $\textsc{UpdateMemory}(s,o,t)$
  \ENDFOR
\ENDFOR
\end{algorithmic}
\end{algorithm}

\section{Overlay-Free Clean-Frame Extraction}\label{sec:clean-extract}
One not-so-obvious hurdle to turning DeepStream from a live-analytics tool to a
data collection tool is obtaining a frame that is both overlay-free and
accompanied by data from the detection. The stock sample apps read pixels at the
same probe they read the metadata at, but \texttt{nvdsosd} draws the bounding
boxes and labels into the same buffer for display. This is adequate when viewing,
but is quietly corrupting the data when it is collected. The frame adjacent to
the metadata is the frame already containing, or soon to contain, boxes burned
into it and a detector trained on such an image can learn to key on the overlay
and not the defect, which is absent at inference time. This simple ``grab the
frame in the detection callback'' strategy thus results in a label-correlated
overlay artifact that is systematic. It is necessary to split the pixel path from
the metadata path and re-join them intentionally for a real clean frame, which
should also be in sync with the metadata path.

\subsection{Decoupled branches and a two-probe split}
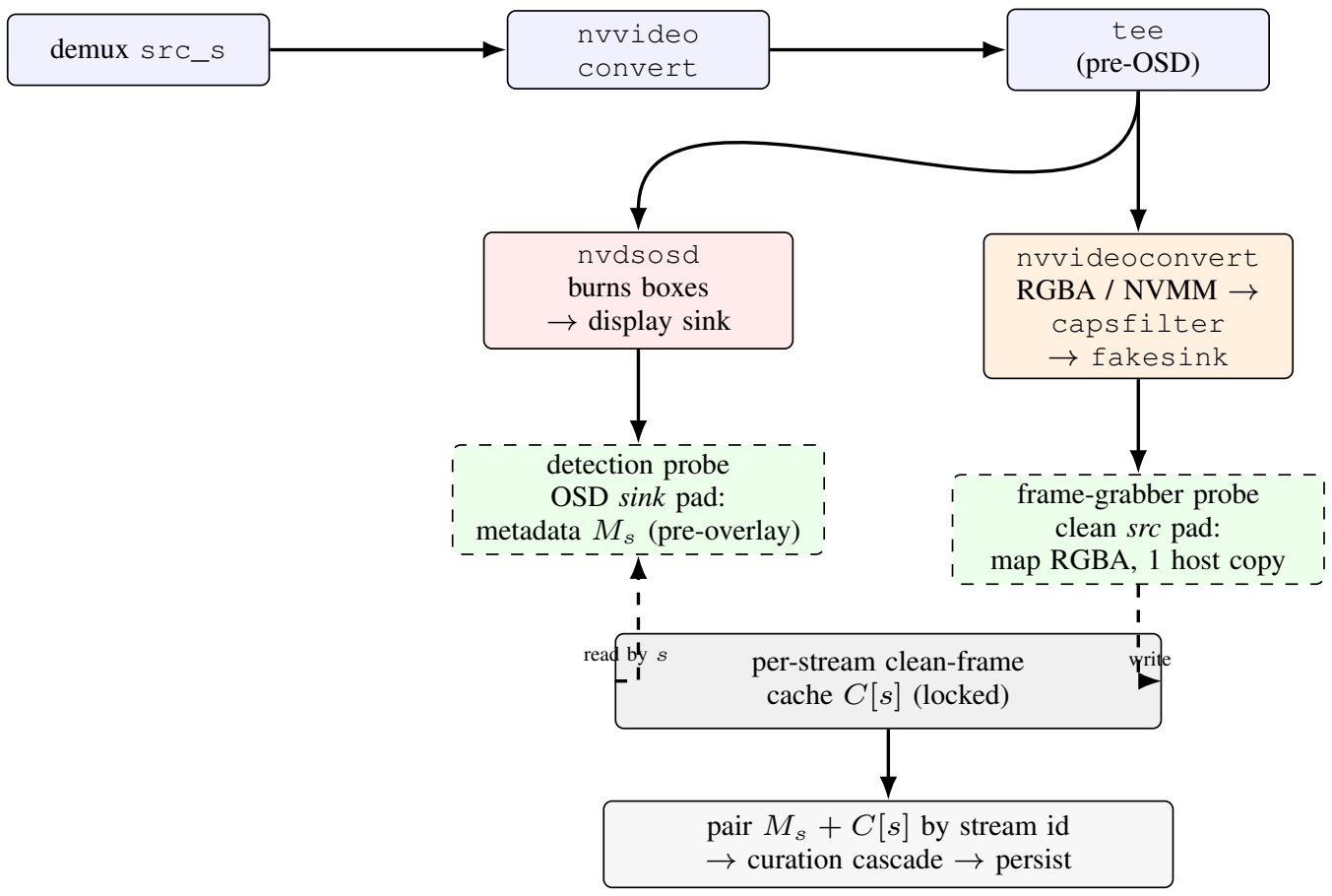
\begin{figure}[htbp]
\centering
\resizebox{\columnwidth}{!}{%
\begin{tikzpicture}[
   node distance=7mm and 20mm, font=\scriptsize,
   cio/.style={draw, rounded corners=2pt, align=center, font=\scriptsize,
              minimum height=6mm, inner sep=3pt, fill=blue!6, text width=20mm},
   cosd/.style={draw, rounded corners=2pt, align=center, font=\scriptsize,
               minimum height=6mm, inner sep=3pt, fill=red!8, text width=24mm},
   ccap/.style={draw, rounded corners=2pt, align=center, font=\scriptsize,
               minimum height=6mm, inner sep=3pt, fill=orange!12, text width=24mm},
   ccache/.style={draw, rounded corners=2pt, align=center, font=\scriptsize,
                 minimum height=8mm, inner sep=3pt, fill=gray!12, text width=44mm},
   cprb/.style={draw, dashed, rounded corners=2pt, align=center, font=\scriptsize,
               inner sep=2pt, fill=green!8, text width=30mm},
   fl/.style={-{Latex[length=2mm]}, thick},
   df/.style={-{Latex[length=2mm]}, thick, dashed}]
  \node[cio] (demux) {demux \texttt{src\_s}};
  \node[cio, right=of demux] (conv) {\texttt{nvvideo}\\\texttt{convert}};
  \node[cio, right=of conv] (tee) {\texttt{tee}\\(pre-OSD)};
  \draw[fl] (demux)--(conv); \draw[fl] (conv)--(tee);
  \node[cosd, below=12mm of conv]  (osd)   {\texttt{nvdsosd}\\burns boxes\\$\rightarrow$ display sink};
  \node[ccap, below=12mm of tee]   (clean) {\texttt{nvvideoconvert}\\RGBA / NVMM $\rightarrow$\\\texttt{capsfilter} $\rightarrow$ \texttt{fakesink}};
  \draw[fl] (tee.south) to[out=-90,in=90] (osd.north);
  \draw[fl] (tee.south) to[out=-90,in=90] (clean.north);
  \node[cprb, below=8mm of osd]   (pA) {detection probe\\OSD \emph{sink} pad:\\metadata $M_s$ (pre-overlay)};
  \node[cprb, below=8mm of clean] (pB) {frame-grabber probe\\clean \emph{src} pad:\\map RGBA, 1 host copy};
  \draw[fl] (osd)--(pA); \draw[fl] (clean)--(pB);
  \coordinate (mid) at ($(pA)!0.5!(pB)$);
  \node[ccache, below=10mm of mid, anchor=north] (cache)
        {per-stream clean-frame cache $C[s]$ (locked)};
  \draw[df] (pB.south) |- (cache.east) node[pos=0.75,above,font=\tiny]{write};
  \draw[df] (cache.west) -| (pA.south) node[pos=0.25,above,font=\tiny]{read by $s$};
  \node[cio, below=6mm of cache, text width=46mm, fill=gray!6] (out)
        {pair $M_s\!+\!C[s]$ by stream id\\$\rightarrow$ curation cascade $\rightarrow$ persist};
  \draw[fl] (cache)--(out);
\end{tikzpicture}}
\caption{Overlay-free clean-frame extraction. A \texttt{tee} placed before
\texttt{nvdsosd} confines bounding-box rendering to the display branch. Two probes
decouple the two products of one buffer: a detection probe on the OSD \emph{sink}
pad reads metadata $M_s$ before overlays are drawn, while a frame-grabber probe on
the clean branch maps the overlay-free RGBA surface with a single host copy. A
per-stream locked cache $C[s]$ re-joins them by stream id, so the persisted image
and its labels are frame-synchronized yet free of burned-in boxes.}
\label{fig:clean}
\end{figure}

Each per-stream path is divided at a \texttt{tee} node that we place between
\texttt{nvvideoconvert} and \texttt{nvdsosd} (Fig.~\ref{fig:clean}), to keep the
overlay in one path. Live monitoring boxes (\texttt{nvdsosd} $\rightarrow$ sink)
are drawn and never written to. The clean branch is the branch we are using with
the buffer, but without applying the overlay (\texttt{nvvideoconvert}
$\rightarrow$ RGBA \texttt{capsfilter} $\rightarrow$ \texttt{fakesink}). Then,
two co-operating probes read the pixels and metadata (per object class, box and
confidence) before any overlay is drawn, and drive the curation cascade: one on the \texttt{nvdsosd} sink pad, one on the clean
branch's src pad, which contains the overlay-free buffer. Tapping before the OSD is what ensures the saved pixels don't contain a box, and using a second probe is what recovers the matching metadata, since the buffer that carries that metadata is precisely the one the OSD mutates.
Reading the metadata on the OSD sink pad, not its src pad, further guarantees
that the parsed boxes describe the clean frame and not a copy of the render
frame.

\subsection{Zero-copy RGBA surface mapping}
The clean branch is forced to RGBA since the Python surface accessor
\texttt{pyds.get\_nvds\_buf\_surface} only exposes packed RGBA surfaces. On
discrete GPUs we set
\texttt{nvbuf-memory-type}\,=\,\texttt{NVBUF\_MEM\_CUDA\_UNIFIED} to make the
surface host-addressable without an explicit device-to-host transfer, which
leaves it in NVMM. The probe maps the surface to a NumPy view, does a single copy to the host memory and converts the RGBA $\rightarrow$ BGR for storage. Using only
one host copy limits CPU usage and keeps the GPU free for the detector. On an
integrated-GPU Jetson device the mapped surface then needs to be unmapped by
calling \texttt{pyds.unmap\_nvds\_buf\_surface}, or else surface memory will be
leaked and the process will eventually end long runs (harmless during a demo, but
fatal for thousands of frames during a field collection).

\subsection{Cross-branch synchronization}
The two probes are fired on separate branches, so they must be paired explicitly. The frame-grabber stores the most recent captured clean frame in each
stream's cache, $C[s]$, with a per-stream lock and an entry for each capture
which records the frame number. The detection probe processes stream $s$ and
reads its $C[s]$ along with the metadata, which it persists with the frame. The hand-off is safe across the two probe threads because of the per-stream lock, and both branches descend from the same pre-OSD buffer, so the cached frame and the metadata are the same source frame, by construction. On warm up (when there is no clean frame) a black
frame is used, as long as it is the right size, to ensure that the metadata logging does not block. It is an overlay free image, gated by a curation cascade
and annotated by a geotagger and the result is the unit consumed by the rest of
the pipeline.

\section{Geotagging, Output Formats, and Session Organization}\label{sec:clean}
\textbf{Geotagging.} A GPS client application reads NMEA fixes (latitude, longitude, speed) asynchronously: the latest fix is appended to each persisted record from the detection to create a geo-referenced corpus which can
be used to map defects to road position. Along with frame timestamps, GPS
timestamps are collected, allowing for fixes to be re-interpolated offline. Fixes
are received asynchronously, so the geotag attached live is not exactly
frame-synchronous, but rather the latest fix, which -- depending on the survey
speed of 30-60 km/h -- will be a few metres off the along-track position; for the
fine-grained mapping of defects, the received frame/GPS timestamp pairs are
therefore re-interpolated offline.

\textbf{Output formats.} There are two layouts: a per camera/per class layout
suitable for human review (which can optionally include per camera detection
boxes for quick visual triage) and a flat YOLO \texttt{images/} + \texttt{labels/} layout directly consumable by standard training tooling, always
without any overlays. The clean-branch guarantee above applies to this layout: no boxes are drawn on the stored frames, only on the review layout. Labels are in normalized YOLO format
$\langle c, x_{\text{ctr}}, y_{\text{ctr}}, w, h\rangle$ based on the actual size
of the clean frame.

\textbf{Metadata schema.} All persisted detections are recorded as one row
containing the image and its entire provenance (capture timestamp and date,
stream and camera index, frame number, object id, class id and name, pixel box
(left, top, $w$, $h$), confidence, and the attached GPS fix), all in one row, under a session identifier. This self-describing per-record schema allows filtering,
mapping to road position and re-labelling the corpus offline without reference to
the live pipeline.

\textbf{Session organization.} The output is rotated into new timestamped session
folders on a regular schedule by a dedicated ``timer thread'', which closes and
reopens all metadata files, atomically mid-run. It limits the size of any one
session, provides robustness to interruptions during long unattended deployments,
and provides an inherent unit for uploading to the cloud. Rotation is time-driven and independent of detection activity, so empty stretches of road still advance the session clock.

\section{Experimental Evaluation}\label{sec:eval}
We test the deployed system on the NVIDIA Jetson AGX Orin (64 GB, NVIDIA
DeepStream 7.0, NVIDIA JetPack 6). The primary detector is an FP16 TensorRT
engine~\cite{nvidia2024tensorrt} based on a YOLOv8
model~\cite{jocher2023yolov8} trained on a custom database of more than 80,000
road-scene images across the target classes, and the pipeline itself can support
any Ultralytics YOLOv8 or YOLO11 model~\cite{ultralytics2024yolov11}. The
training corpus was created from three sources: the public RDD2022 road damage
dataset~\cite{arya2022rdd2022}, curated frames from road footage,
and frames collected by the rig itself. Labels were generated using an
auto-annotation pipeline~\cite{ramkumar2025autoannot}, using a lightweight YOLO
model to pseudo-label frames, validated in Roboflow~\cite{dwyer2024roboflow} and refined through human-in-the-loop review. Reported dataset and telemetry figures are based on real deployment logs and the road-anomaly taxonomy consists of six defect / asset classes: road markings, blurred crosswalk markings, cracks, potholes, blurred lane markings, and roadside poles.

\subsection{Curated dataset yield}
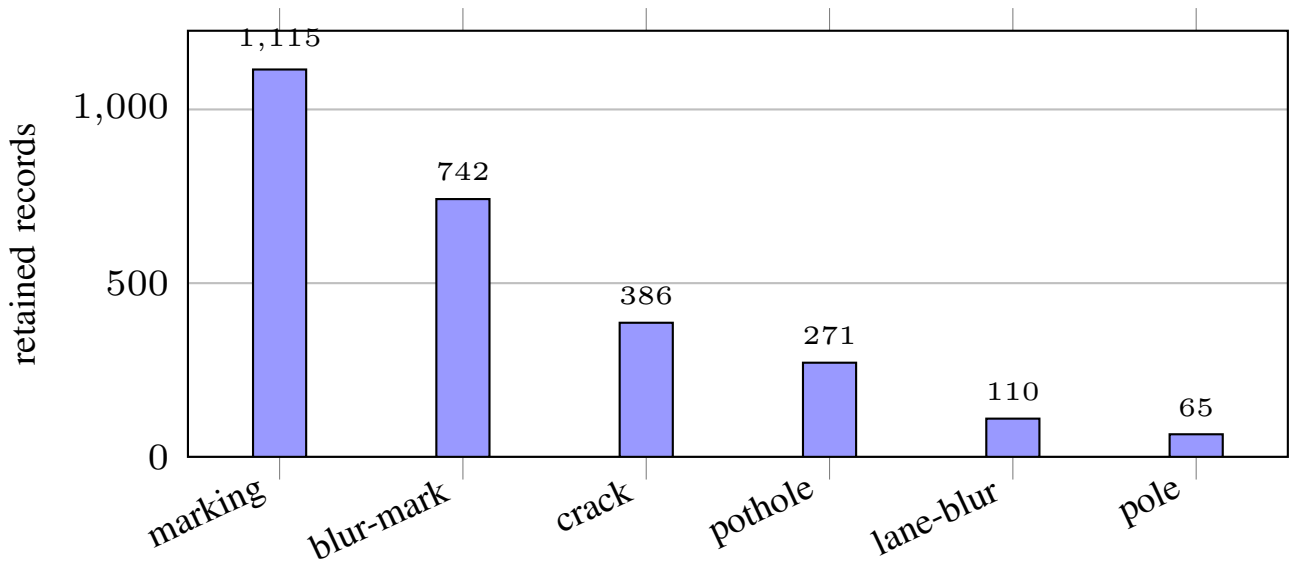
\begin{figure}[htbp]
\centering
\begin{tikzpicture}
\begin{axis}[
  width=\columnwidth, height=4.4cm,
  ybar, bar width=10pt,
  ylabel={\scriptsize retained records},
  symbolic x coords={marking,blur-mark,crack,pothole,lane-blur,pole},
  xtick=data, x tick label style={rotate=25,anchor=east,font=\scriptsize},
  ytick style={draw=none}, ymajorgrids, ymin=0,
  nodes near coords, every node near coord/.append style={font=\tiny},
  tick label style={font=\scriptsize}, ylabel style={font=\scriptsize}
]
\addplot[fill=blue!40] coordinates {
  (marking,1115) (blur-mark,742) (crack,386) (pothole,271) (lane-blur,110) (pole,65)
};
\end{axis}
\end{tikzpicture}
\caption{Realized class distribution of retained records. The long-tailed
profile, dominated by surface markings and cracks, motivates in-loop curation:
recording everything spends most storage on the head of this distribution and on
empty road.}
\label{fig:dist}
\end{figure}

The system retrieved 2,714 anomaly records\footnote{The per-class histogram sums to 2{,}689; the remaining 25 records are in a seventh, since-disabled class (high-threshold manhole detector), not reported in the taxonomy.} that were saved into 1,750 overlay-free images, with metadata and, where a fix was available, one of 1,218 GPS coordinates (Table~\ref{tab:dataset}). Notably, the cascade reduced the image count by 35.5\%, condensing 2,714 object-level detections into 1,750 stored frames, as it saw many of the detections as co-occurring and persistent, and collapsed them
into fewer images using temporal-redundancy suppression and multi-object framing.
Figure~\ref{fig:dist} displays the actual class distribution, and it is
definitely a long-tail distribution, where common surface markings and cracks are overwhelming, exactly the structure that makes indiscriminate recording wasteful and targeted curation valuable.

\begin{table}[htbp]
\caption{Curated Road-Anomaly Corpus (Measured from Deployment Logs)}
\label{tab:dataset}
\begin{center}
\begin{tabular}{lr}
\toprule
\textbf{Quantity} & \textbf{Value} \\
\midrule
Retained anomaly detection records & 2{,}714 \\
Stored overlay-free images & 1{,}750 \\
Image reduction vs.\ per-detection saving & 35.5\,\% \\
Road-defect / asset classes & 6 \\
GPS fixes logged & 1{,}218 \\
Mean detections per stored image & 1.55 \\
\bottomrule
\end{tabular}
\end{center}
\end{table}

\subsection{Throughput and scaling}
Table~\ref{tab:perf} presents the end-to-end aggregate throughput for the same
device with the number of concurrent 1080p streams increasing. Real-time 30 fps
with a single stream in display only mode. The dual-branch clean-capture path
introduces a copy and convert cost per stream, which lowers aggregate throughput at three streams (18-20 fps); as more streams are added, \texttt{nvstreammux} batches them through a single shared detector pass, so five streams recover to 25-26 fps. The pipeline leaves the GPU headroom for the detector unspent since only one host copy is done per retained frame, and the survey collection throughput
remains ample since not all frames need to be stored.

\begin{table}[htbp]
\caption{Throughput vs.\ Concurrent Streams (Jetson AGX Orin, 1080p, FP16)}
\label{tab:perf}
\begin{center}
\begin{tabular}{ccccc}
\toprule
\textbf{Streams} & \textbf{Resolution} & \textbf{Aggregate FPS} & \textbf{GPU util.} & \textbf{Mode}\\
\midrule
1 & 1080p & 30    & $\sim$15\% & single \\
3 & 1080p & 18--20 & $\sim$45\% & dual-branch \\
5 & 1080p & 25--26 & $\sim$70\% & dual-branch \\
1 & 4K    & $<$10 & $\sim$90\% & dual-branch \\
\bottomrule
\end{tabular}
\end{center}
\end{table}

\subsection{Power and thermal sustainability}
For a system which must operate for hours on a moving vehicle, sustained
operation is more important than peak throughput. Table~\ref{tab:power} contains on-device telemetry data from three continuous data collection runs (602 samples) logged via the platform's hardware monitors using
\texttt{jtop}~\cite{bonghi2024jetsonstats}. Representative multi-camera collection sessions: $\sim$15 (Run A) and $\sim$7 (Run B) minutes. Run C exercises the full sensor rig (three global-shutter monocular cameras, one 4K, and a ZED stereo camera with two imagers, 6 streams; video encoding and GPS logging run concurrently) and is the heaviest sustained operating point we measured. Average board power was 43 W (lighter
sessions), 58 W (full rig, peak 63 W) and was mostly affected by the GPU rail's
dynamic power draw (22-32 W). For context, this draw is within the power envelope of the AGX Orin and is not as intensive as running the 4K sensor through
the detector continuously would be as part of a survey vehicle's auxiliary power
budget - the 4K sensor would instead cause the GPU rail to become saturated for a small percentage of the useful captures. Runs A and B junction temperatures stabilized near 61\textdegree C / 57\textdegree C (CPU / GPU) and rose only to 68\textdegree C / 66\textdegree C under the full rig, with the fan at 30-64\% duty. These temperatures are
well below the device's thermal-throttle limit, thus allowing the platform to sustain continuous curation indefinitely without the clock being throttled down. The memory
footprint grew proportionally with the number of streams active (from
$\sim$13.6 GB on the lighter configuration to $\sim$22 GB on the six-camera configuration) and remained constant throughout each run, verifying that the
memory state does not grow over time for the single-copy frame path.

\begin{table}[htbp]
\caption{Measured On-Device Telemetry During Live Collection (Jetson AGX Orin;
Three Runs, 602 Samples). Run~C is the Full Six-Stream Rig (3 Mono + 1 4K + ZED
Stereo Pair) with Concurrent Encoding and GPS.}
\label{tab:power}
\begin{center}
\setlength{\tabcolsep}{4pt}
\resizebox{\columnwidth}{!}{%
\begin{tabular}{lccc}
\toprule
\textbf{Metric} & \textbf{Run A (15\,min)} & \textbf{Run B (7\,min)} & \textbf{Run C (8\,min)}\\
\midrule
CPU utilization (\%)        & 43.4 (26--58) & 35.4 (8--59)  & 55.5 (41--68)\\
GPU utilization (\%)        & 51.4 (0--99)  & 45.8 (3--99)  & 73.3 (3--99)\\
Memory used (GB)            & 15.7          & 13.6          & 21.6\\
Board power (W)             & 46.2 (30--56) & 43.2 (29--53) & 58.0 (38--63)\\
\;\;GPU-rail power (W)      & 24.0          & 21.5          & 32.2\\
\;\;CPU-rail power (W)      & 8.9           & 8.7           & 10.2\\
CPU temp ($^\circ$C)        & 61.0 (max 64) & 56.8 (max 61) & 68.4 (max 70)\\
GPU temp ($^\circ$C)        & 57.3 (max 62) & 53.0 (max 57) & 65.5 (max 67)\\
Fan duty (\%)               & 49.8          & 29.4          & 64.2\\
\bottomrule
\end{tabular}}
\end{center}
\end{table}

\subsection{Effect of the curation cascade}
The cascade effect is observed both in the analysis and in the corpus. In the
model of temporal gates, a single frame is stored for an object when it is held
at detector rate $f$ for some time $\Delta$ (e.g. $\Delta = 1$ s at $f = 25$ fps gives $\eta_4 \approx$ 0.04 for that object). Empirically, the measured 1.55 detections per stored image and the 35.5\% reduction in number of
images after redundancy suppression confirm that a significant reduction in the
size of the written corpus is achieved while preserving one representative image per distinct anomaly event. This reduction is directly related to reduced
storage, upload, and most importantly, labelling cost, with no additional inference.

\subsection{Foveated triggering in the field}
To quantify the selectivity of the foveated trigger, we instrument one full-rig
session (the same deployment used in the profile above, Run C). The forward wide angle trigger camera captured 1,374 frames in which a pole was detected, while the projected-ROI containment and scale gate fired the narrow-FOV 4K camera only 16 times (about 1.2\% of those frames). This is not a missed-detection rate; most
of the 1,374 frames have poles that are still far off, partially cut off, or below the scale threshold. Many of the frames in this series are successive images of the
same pole as the vehicle approached. The gate is instead built to fire only once, on the single frame in which a structure is fully framed and is sufficiently close to be resolved in high detail.

What makes the design pay off in compute is that it's selective. A single 4K stream run continuously through the detector occupies the device almost entirely ($<$10 fps at $\sim$90\% GPU utilization by itself)
and batching the 4K camera with the wide cameras would consume most of the
inference budget, leaving little to drive the trigger. Instead, the high
resolution sensor is gated on, and read out only on $\sim$1.2\% of the frames,
while the rest of the continuous compute budget is used by the cheap wide angle detector, and every well-framed structure is still captured in full detail.

\begin{figure}[htbp]
\centering
\begin{tabular}{@{}c@{\hskip 4pt}c@{}}
\includegraphics[height=4.4cm]{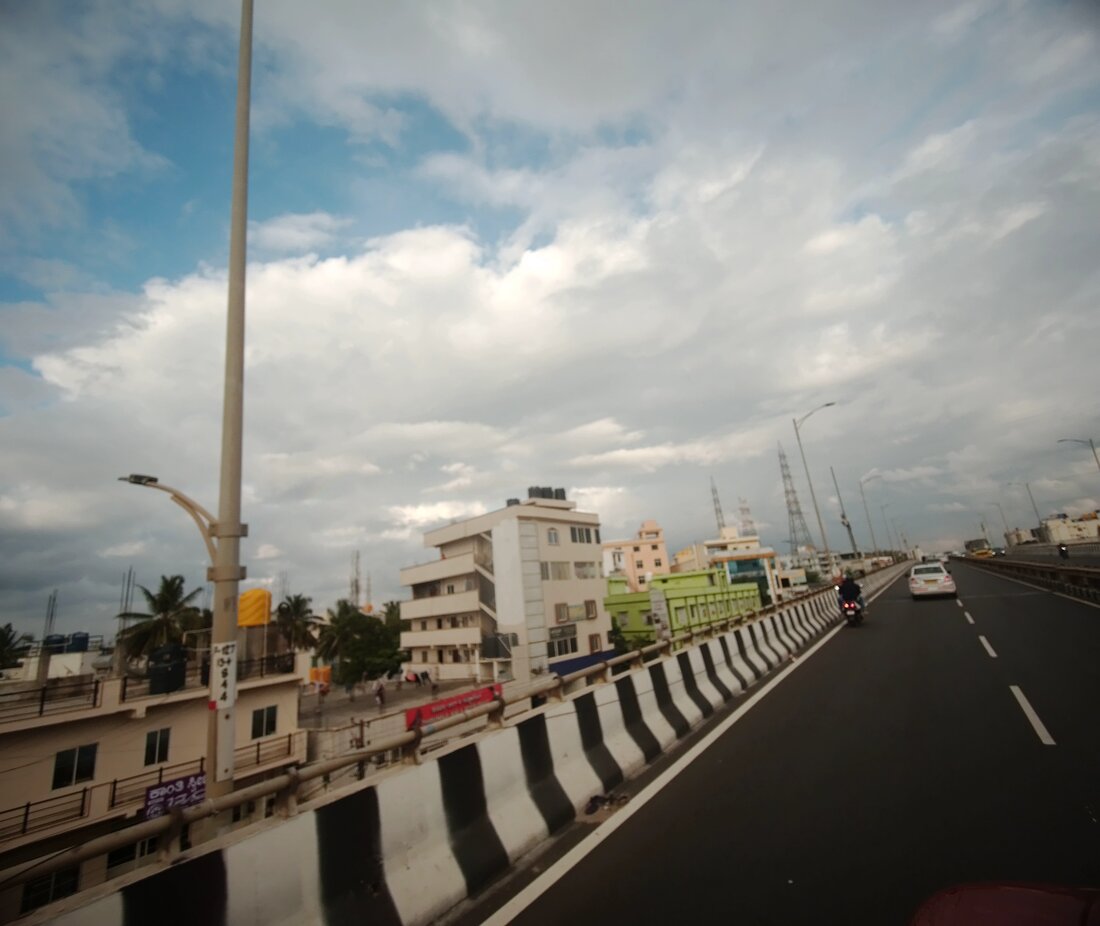} &
\includegraphics[height=4.4cm]{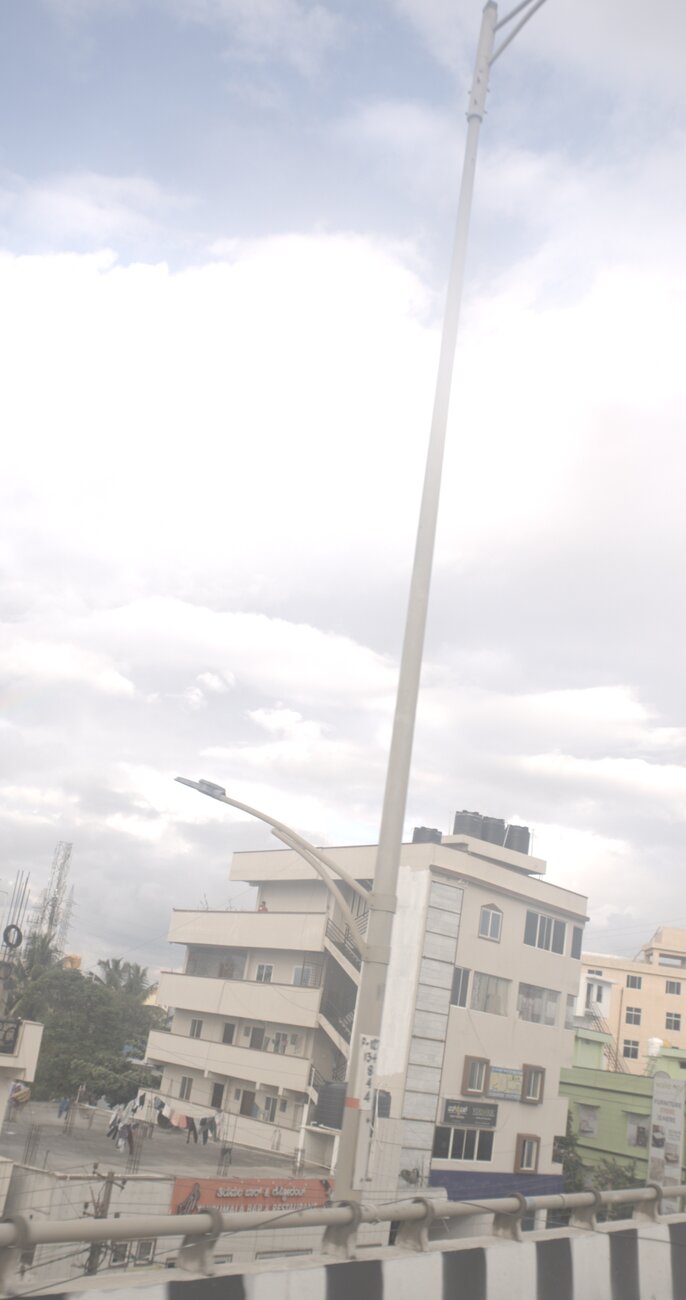}\\[1pt]
{\scriptsize (a) wide trigger camera (stream~0)} &
{\scriptsize (b) 4K capture}
\end{tabular}
\caption{A real matched foveated-trigger event from a live survey (frame $1009$).
\textbf{(a)} The wide-angle trigger camera detects a roadside pole (confidence
$0.35$); the detection falls inside the projected narrow-FOV footprint and exceeds
the pole scale threshold, so it fires the high-resolution camera. \textbf{(b)} The
resulting overlay-free 4K capture, taken $0.13$\,s later, frames the same pole at
much higher detail. Both frames are stored clean (no burned-in boxes) and paired
with the GPS fix $12.8759^\circ$N, $77.6483^\circ$E.}
\label{fig:foveated-real}
\end{figure}

A pole is detected with confidence of 0.35 in the wide frame (geotagged 12.8759\textdegree N, 77.6483\textdegree E) and is large enough to trigger the camera, which produces a
high-resolution portrait image 0.13 s later that can resolve the pole in detail
that the wide camera cannot (Fig.~\ref{fig:foveated-real}). The same applies to camera class routing (Stage 3): in the same session, blurred lane markings were stored only from the centre camera and pole captures only from the 4K sensor, with no cross-camera duplication. Combined, these validate in the field what the cascade
is intended to accomplish: to convert a low cost, continuous detection into a sparse, high-detail capture stream without running detection on the high-resolution sensor.

\section{Discussion and Limitations}
The foveated trigger assumes approximate boresight alignment and a common optical axis; the mounting-offset terms $(\sigma_x, \sigma_y)$ do account for some degree of misalignment, but strong parallax at close range or large baselines would necessitate true extrinsic calibration. The geometric gate is based on the apparent size as a proxy to range; a depth or stereo cue would make scale gating exact. The temporal gate trades off recall of repeat views for compactness, which is intended here, but deployments that require multiple viewpoints of one fault would relax $\rho$ or $\Delta$. The reports that we do are an evaluation of
what the pipeline is delivering in the field, what it's designed to deliver---the
clean, geo-referenced corpus that we have, with a significantly reduced number of
stored images in our edge power and thermal budget. One would expect that the
downstream training-value study it would enable, comparing detectors trained on the curated corpus with detectors trained on the exhaustively recorded corpus at a matched labelling budget, is the natural next experiment rather than a claim made here.

\section{Conclusion and Future Work}
We introduced an edge-native pipeline which moves the data selection logic into
the acquisition loop, solving three default failure modes of DeepStream enabled
collection: redundant and out-of-domain frames are dropped before they are written (storage), the high resolution sensor is not included in the downstream continuous
inference batch (compute), and overlay-free pixels are extracted along with their
metadata (data quality). On a Jetson AGX Orin, the system curated 2,714 geotagged anomaly records into 1,750 overlay-free images at 43-58 W, with thermals staying stable and junction temperatures $\le$70\textdegree C even under a full 6 camera setup, demonstrating practicality for hours-long vehicle deployment.

Future work involves (i) a controlled downstream study to compare detectors
trained on curated versus exhaustively recorded corpora at matched labelling
budgets, (ii) replacing apparent-size scale gating with stereo/LiDAR depth for
exact, range-aware triggering, (iii) a learned, uncertainty-aware admission
policy that adapts the per-class and IoU thresholds online to scene novelty, (iv)
a bandwidth-aware, priority-ordered cloud upload of session shards, and (v)
closing the loop with active learning that keeps retaining frames the current
model finds challenging. The clean-capture, redundancy-suppression, and session-rotation core is released as a generalized open-source reference implementation to enable these directions and reproduction~\cite{ramkumar2025toolkit}; the foveated cross-camera trigger and camera-class routing are provided as deployment-specific reference code.

\end{document}